\documentclass[11pt]{article}
\usepackage[preprint]{acl}
\usepackage{times}
\usepackage[T1]{fontenc}
\usepackage[utf8]{inputenc}
\usepackage{microtype}
\usepackage{graphicx}
\usepackage{booktabs}
\usepackage{xcolor}
\usepackage{textcomp}
\usepackage{enumitem}
\setlist[itemize]{leftmargin=1.1em,labelsep=0.45em,itemsep=2pt,parsep=0pt,topsep=3pt}
\let\aclbibliography\thebibliography
\def\thebibliography#1{\aclbibliography{#1}\setlength{\itemsep}{1pt}\setlength{\parsep}{2pt}}
\makeatletter\@beginparpenalty=10000 \makeatother

\renewcommand{\arraystretch}{1.1}
\newenvironment{widetable}[1]{\small\begin{tabular*}{\textwidth}{@{\extracolsep{\fill}}#1@{}}}{\end{tabular*}}
\newcommand{\luna}{gpt-6-luna}


\title{Models Need Degrees: Teaching a Small Medical Language Model\\ a Job's Skills Before the Job}
\author{\begin{tabular}{@{}c@{\hspace{3em}}c@{}}\textbf{Ali Rahbar} & \textbf{Shahdad Kompani} \\ {\mdseries\ttfamily ali@usejar.ai} & {\mdseries\ttfamily shahdad@appfi.dev}\end{tabular}}

\newcommand{\repourl}{https://github.com/jarkeeper/models-need-degrees}
\hypersetup{pdftitle={Models Need Degrees: Teaching a Small Medical Language Model a Job's Skills Before the Job},pdfauthor={Ali Rahbar and Shahdad Kompani}}
\begin{document}
\raggedbottom
\maketitle

\begin{abstract}
Before a small language model learns a job, does it help to teach it the job's skills first? We test this on one real job: reading the summary of a clinical trial and deciding whether, compared with treatment B, treatment A made a result go up, go down, or make no clear difference. We compare four kinds of first lessons on the same trial summaries, with equal numbers of examples and training steps. Where lessons need labels, a larger model wrote them, except for one lesson on p-values that code labelled. Every version then trains on the same 50 or 250 questions answered by medical doctors. On 2,088 locked questions and with 250 doctors' labels, lessons in five skills score 89.5 macro F1, against 80.6 with no first lessons (a gain of 8.9 points, 95\% interval 6.9 to 11.0) and 82.0 with fill-in-the-blank on the same text (7.5 points, 6.0 to 9.1). Practising the job itself scores 91.8. It is ahead of the skills in all 10 repeats, by 2.2 points on average, which is less than the 3 points we had fixed in advance as the smallest gap that counts. Two of the five skills together give the job's answer. The other three alone score 84.9, and we cannot claim that they help: their gain over fill-in-the-blank was 2.92 points. The model that practised the job scores 91.4 before it sees a single doctor's label, close to the 92.1 of the larger model that labelled its lessons. All of this holds for one model and one job.
\end{abstract}

\section{Introduction}
People often study before they start a job. A degree teaches the parts of the work first, and practice at the whole comes later. Small language models are often trained for a job in one step, on examples of the job itself. When those examples need an expert, there are few of them, so it is common to train the model on something else first \citep{phang2018,vu2020}. What should that something else be: the skills the job is made of, or the job itself, practised on cheaper labels?

Earlier results point both ways. Networks given intermediate concepts as targets solved an image task on which the standard methods they tried failed \citep{gulcehre2016}. In theory, learning the parts of a system can need far fewer examples than learning the whole from end to end \citep{shalevshwartz2016}. On the other side, models trained only on the final answers to maths problems made about as many final mistakes as models trained on every step, with less labelling \citep{uesato2022}, and language models taught separate skills often fail to combine them \citep{he2026,lin2026}. People are no simpler. A review of 37 studies of two ways to train people found that practising the parts of a task generally hurt when the parts are later done at the same time, but not when they are done one after another \citep{wickens2013}.

We test the question on one real job: reading the summary of a clinical trial and saying whether one treatment made a result go up, go down, or make no clear difference compared with another. This matters because medical evidence is still collected largely by hand. A systematic review took 67 weeks on average from its registration to its publication \citep{borah2017}, and pulling results out of trial reports is one of the slow and costly steps \citep{nye2020,wadhwa2023}. Labels for this job need medical doctors \citep{lehman2019}, so it is a natural case for lessons written by a larger model.

We compare four kinds of first lessons: the job's five skills, the job itself, the three basic skills without the two that together give the answer, and plain fill-in-the-blank on the same text. All four use the same trial summaries, the same number of examples and the same number of training steps. Every version then trains on the same few questions answered by doctors, and is tested on other questions answered by doctors. The rules for what counts as a win were fixed before the final runs. We found no earlier study that makes these comparisons together on a real job.

We find three things:
\begin{itemize}
\item \textbf{The skills help.} With 250 doctors' labels they add 8.9 points over no first lessons and 7.5 over reading the same text.
\item \textbf{Much of the help is close to the job.} The skills beat the basics by 4.6 points, and we cannot claim that the basics alone help.
\item \textbf{Nothing shows that skills are better than practice.} Practising the job was ahead in all 10 repeats, by 2.2 points, which is less than the gap we required.
\end{itemize}
In the terms of the title, a model with a degree did better than one without. A model that had practised the job, on labels from a larger model, needed no degree to do at least as well in these runs.

\section{Related Work}

\paragraph{Training on something else first.} Extra training on a large labelled task can improve a pre-trained model on a smaller one, most of all when the smaller one has little data \citep{phang2018,vu2020}. In a study of 110 pairs of tasks, first tasks that need inference and reasoning tended to work best \citep{pruksachatkun2020}. It can also do harm: in another study 44\% of the pairs tried on one model got worse \citep{poth2021}. The gain need not come from what the first task teaches. Telling real text from machine-written text, a task with no complex skill in it, helped a range of later tasks \citep{chang2021}, and so can more fill-in-the-blank on text from the same field \citep{gururangan2020}. Our version that only reads the same text measures this part of the gain. These studies choose among existing datasets. We build the first lessons from the parts of the job.

\paragraph{Skills or the whole job.} Models that predict concepts named by people first, and the answer from those concepts, can match models trained straight on the answer \citep{koh2020}. For language models the picture is mixed. \citet{cheng2025} found that training directly on a combined task reached 90\% on familiar cases and 18\% on new ones, and that separate skills paid off on the new ones only once reinforcement learning on the combined task followed. \citet{he2026} found that training on single skills did not reliably carry over to tasks that combine them, while training on the combined tasks carried over better in the other direction. Skills learned separately can interfere with each other \citep{lin2026}, may need a format made for joining them \citep{yin2026}, and may not combine unless the training examples truly need every step \citep{ma2026}. These five studies use mostly synthetic tasks and models that write text. In financial language tasks, training on several skills at once worked when they were varied but related \citep{ni2023}. We add a real job, a small model that picks among options, test answers from doctors, and equal training for skills and job.

\paragraph{Order and forgetting.} Training from easy to hard helped in early work \citep{bengio2009}. Later studies found that random order usually does as well \citep{wu2021,surkov2022,mordig2026}, though easy-to-hard helped when training time was short or the data were noisy \citep{wu2021}. Networks trained on one task after another tend to forget the earlier ones \citep{kirkpatrick2017}, and mixing old data back in can even help the new task \citep{kotha2026}. Our lessons come in one fixed order without such mixing, so we see forgetting but cannot say whether another order would do better.

\paragraph{Labels from a larger model.} Teaching a small model from the outputs of a large one is well established \citep{hinton2015}. Over 14 text classification tasks, the median gap between training on GPT-4's labels and on people's was 0.039 F1 \citep{pangakis2024}, and distilling a large model is often cheaper than paying for more labels \citep{kang2023}. Asking the large model for its reasons as well, and training on both, needs fewer examples \citep{hsieh2023}. \citet{khan2026} raised a model much like ours, which also picks among named options, from 69.4\% to 86.9\% accuracy with 2,818 machine-labelled rows, but its test labels came from a machine too. There are warnings: small models trained this way can score lower and vary more between runs than with human labels \citep{lu2025}. Adding as few as 125 examples from people improved models trained only on synthetic data \citep{ashok2025}. Our second stage adds 50 or 250 doctors' labels in the same way.

\paragraph{This job.} \citet{lehman2019} introduced the job and its first dataset, and \citet{deyoung2020} enlarged it. The first paper already tried something close to teaching a skill first: it trained the model's attention to find the evidence before training it on the job. The gains were modest, and the skill fell away sharply once training on the job began. Others pull treatments, results and findings out of trial reports together \citep{nye2020,wadhwa2023}. \citet{jin2020} predict a trial's result before it is known. They first train on millions of sentences that compare treatments, collected without expert labels, which is similar in spirit to our job lessons. The most recent work we found gives a larger model the article. Its released version reaches 92.5 macro F1 on the public test split \citep{li2026}. Its questions and input differ from ours, so the scores cannot be compared.

\paragraph{Swaps, and knowing without using.} If A beat B, then B lost to A. Models can be trained to respect such rules \citep{asai2020}. Editing examples so that the answer changes makes models rely less on misleading cues \citep{kaushik2020}, but the benefit elsewhere is mixed \citep{huang2020,joshi2022}. On this job, the released model of \citet{li2026} changed only 67\% of its up and down answers when the treatments were swapped. We score swapped questions too. Models can hold knowledge that their answers do not use \citep{ravichander2021}, and can answer every part of a question correctly and still get the whole wrong \citep{press2023}. We check ours for this.

\section{The Job and the Test Questions}

\paragraph{The job.} The model reads the title and abstract of a clinical trial and one question. Compared with treatment B, did treatment A make a given result go up, go down, or make no clear difference? It picks one of these three answers.

\paragraph{Doctors' questions.} The questions and answers come from Evidence Inference 2.0 \citep{lehman2019,deyoung2020}, where medical doctors answered questions about published trials and marked the text that supports each answer. Doctors also wrote most of the questions. The doctors read full articles. Our model reads only the title and abstract, so we keep a question only if all of these hold:
\begin{itemize}
\item the dataset marks its label and its reasoning as valid;
\item at least one marked piece of evidence appears in the title or abstract;
\item all its valid labels agree;
\item the title and abstract together have 80 to 600 words.
\end{itemize}
The dataset's ``abstract'' files need care. Of its 3,285 files, 2,334 also contain body text from the article. We cut every file at the end of the abstract, so scores published for the abstract-only task may not be comparable with ours.

\paragraph{Splits.} This leaves 5,930 questions from 2,402 articles. We split them by article: 3,242 questions to train on (1,316 articles), 600 for choosing settings and versions (244 articles, the dataset's own validation split), and 2,088 locked for the final test (842 articles). The locked set is the dataset's test split plus 600 articles drawn at random from its training split. Of the locked answers, 685 are up, 601 are down and 802 are no clear difference. In 74 locked questions one side of the comparison is a time point, such as ``baseline'', and not a treatment. No model we trained answered a locked question before the final runs. The locked questions' articles and right answers were used earlier, in the simulations that helped set the number of repeats (Section~\ref{sec:rules}).

\section{Lessons and Versions}

\paragraph{Findings.} The lessons are built from 25,000 other trial summaries in PubMed: open-access randomised trials in English, 80 to 600 words long. We removed every article in the doctors' dataset, matched by its PubMed Central number or by a nearly identical title. Up to 600 trials added to PubMed after the larger model's knowledge cutoff were included on purpose, and the rest were drawn at random. A larger model, \luna{} from OpenAI at low reasoning effort, listed up to five findings per summary. A finding names two treatments, one result, the answer (up, down or none), and the sentence that supports it. Code then removed findings that contradicted the only p-value in their sentence, compared with a time point, repeated another finding or had missing parts. This left 67,814 findings from 20,105 summaries. A further 87 summaries were removed because they share a trial registration number with an article behind one of our questions. We used only findings from which every lesson can be built.

\paragraph{Lessons.} Each finding gives five questions in every version, so versions differ only in what is asked. Table~\ref{tab:lessons} shows the five skills on an invented trial.

\begin{table*}[t]
\centering
\begin{widetable}{llll}
\toprule
Skill, in teaching order & Example question & Options & Label from \\
\midrule
1. Name the parts & What is ``drug X''? & studied / compared with / result & \luna \\
2. Read the statistics & It reports p = 0.003. Is that a clear difference? & yes / no & code, at 0.05 \\
3. Difference or not & Was there a clear difference in pain score? & yes / no & \luna \\
4. Direction & Which had the higher pain score? & drug X / placebo & \luna \\
5. Find the sentence & Which sentence reports the comparison? & four sentences of the summary & \luna \\
\bottomrule
\end{widetable}
\caption{The five skills, shortened, on an invented trial of drug X against placebo. ``Difference or not'' and ``direction'' together give the job's answer. The other three are the basic skills.}
\label{tab:lessons}
\end{table*}

Some questions cannot be asked of every finding. If a summary has no usable p-value, ``read the statistics'' becomes another ``name the parts'' question with two options. The same happens to ``direction'' when there was no clear difference.

\begin{figure*}[t]
\centering
\includegraphics[width=\textwidth]{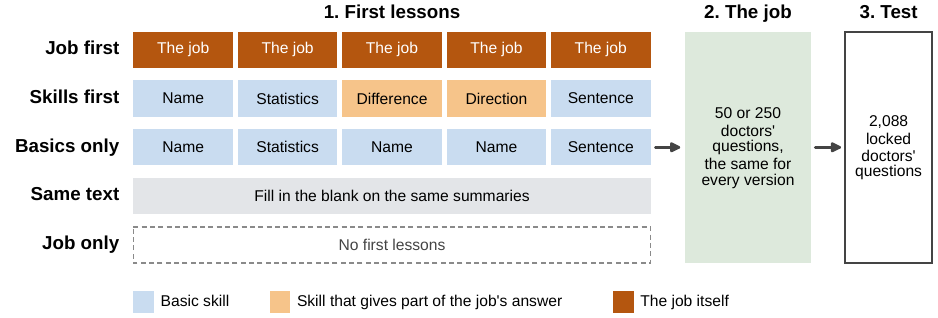}
\caption{The five versions. Each small block is one lesson of 30,000 questions, one per finding. Table~\ref{tab:lessons} explains the skills.}
\label{fig:design}
\end{figure*}

\paragraph{Versions.} We compare five (Figure~\ref{fig:design}):
\begin{itemize}
\item \textbf{Job first.} The job question itself, five times per finding in different words.
\item \textbf{Skills first.} All five skills, one lesson after another.
\item \textbf{Basics only.} The three basic skills, word for word as in skills first. Two more ``name the parts'' questions replace ``difference or not'' and ``direction''.
\item \textbf{Same text.} Fill in the blank on the same summaries, with 15\% of the tokens hidden, the share BERT uses \citep{devlin2019}. It shows what reading the extra text does by itself.
\item \textbf{Job only.} No first stage.
\end{itemize}
Within a repeat, the four versions with a first stage use the same 30,000 findings, 150,000 examples and 4,690 training steps. Then all five train on the same doctors' labels.

\paragraph{Swapped questions.} Questions that name both treatments appear with the two swapped about half the time. In job first this can change the right answer: ``up'' becomes ``down''. In the first stage of skills first and basics only it never does, because the answer is a name, a sentence, or whether there was a difference. In the second stage every version practises swapped doctors' questions whose answers do change.

\section{Model and Training}

\paragraph{Model.} All versions start from BioClinical ModernBERT-base \citep{sounack2025}, a ModernBERT encoder \citep{warner2025} trained further on medical text. It answers with its own fill-in-the-blank output, an approach used for few-shot classification by \citet{schick2021}. Each option is followed by one blank. The option whose blank most prefers ``yes'' over ``no'' is the answer. No layers are added, so a skill cannot get stuck in an output layer that the job never uses.

\paragraph{First stage.} We train with AdamW \citep{loshchilov2019}, weight decay 0.01, gradient clipping at 1.0 and batches of 32. The learning rate rises over the first 10\% of steps and then falls in a straight line to zero across all five lessons. Lessons come one after another, and examples are shuffled within a lesson. Training uses 16-bit arithmetic where the software allows it, and the model answers in full precision.

\paragraph{Second stage.} Each version then trains on 50 or 250 doctors' questions at a learning rate of $3\times10^{-5}$ with batches of 16 and a new schedule of the same shape. Within a repeat every version gets the same questions, and the 50 are part of the 250. Job only makes 40 passes over them (160 or 640 steps). The other versions make 10 (40 or 160 steps).

\paragraph{How settings were chosen.} A pilot with 3,000 findings and two repeats on the 600 validation questions chose the first-stage learning rate of each version from $10^{-5}$, $3\times10^{-5}$ and $10^{-4}$, and the number of passes of job only from 10, 20 and 40 (Appendix~\ref{app:tuning}). Three choices lie at the edge of what we tried: job only at 40 passes, job first at $10^{-4}$ and same text at $10^{-5}$. Better settings may lie beyond them. Only job only had its number of passes tuned. Basics only was not in the pilot and took the settings of skills first.

After the results we checked whether the unequal number of passes matters (Section~\ref{sec:extra}).

\section{How Good Are the Lesson Labels?}

Two different checks give similar numbers and should not be mixed up.
\begin{itemize}
\item \textbf{Against doctors.} Asked the doctors' own questions, \luna{} agrees with them on 94.0\% of the 600 validation questions and on 92.1\% of the 2,088 locked ones (macro F1 92.1). This uses a different prompt from the one that made the lessons.
\item \textbf{The lesson labels themselves.} GPT 6.3 Astra, another OpenAI model, read 600 random findings twice without seeing \luna's answers. In 94.2\% (95\% interval 92.0 to 95.8) both readings gave the same answer as \luna{} and accepted the names of the treatments and the result. The most common problem left was an answer that gave a direction when the summary only said a result ``improved''.
\end{itemize}
An earlier prompt was right only about 86\% of the time, by a rougher estimate. It was corrected once and its labels were not used. Both models come from the same company and may share mistakes. We have no blind human check of the lesson labels. A person approved the checker's answers to 89 findings from the earlier prompt, but only after seeing them. The doctors' answers are the only independent human check, and they test a different prompt.

\section{Scores and Rules}
\label{sec:rules}

\paragraph{Scores.} The main score is \textbf{macro F1}, the average of the F1 scores of the three answers, out of 100. The second is \textbf{right both ways round}: the share of questions answered correctly both as written and with the two treatments swapped. Questions that compare with a time point are left out of the second score.

\paragraph{Rules fixed in advance.} Before the final runs we fixed the questions, code, settings, comparisons and claims in the project's repository, with hashes of the locked files. This was not registered with an outside service. The main result is six comparisons on macro F1 with 250 doctors' labels. One version beats another when the corrected p-value is below 0.05 \emph{and} the gap is at least 3 points. ``All five skills help'' needs skills first to beat both job only and same text. ``Basics help'' needs the same of basics only. Everything else we report is marked as secondary, meaning planned but supporting no claim, or as unplanned.

\paragraph{Statistics.} Each version ran 10 times at each number of labels, with random seeds not used to choose settings: 100 final runs. The runs with 50 and 250 labels in a repeat share one first stage. Repeats matter here because the same training with another seed can give clearly different scores \citep{dodge2020,mosbach2021}. Versions are compared repeat by repeat. The error comes from resampling both articles and repeats 10,000 times, because questions about one article are linked. Intervals and two-sided p-values use a t distribution with degrees of freedom from \citet{satterthwaite1946}, since there are only 10 repeats. The six p-values are corrected together with Holm's method \citep{holm1979}. Many experiments in the field are too small to detect the gaps they look for \citep{card2020}. In simulations made before the final runs, a true gain of about 4 points counted as a win 90\% of the time and one of about 3 points 46\% of the time.

\section{Results}

\begin{figure*}[t]
\centering
\includegraphics[width=\textwidth]{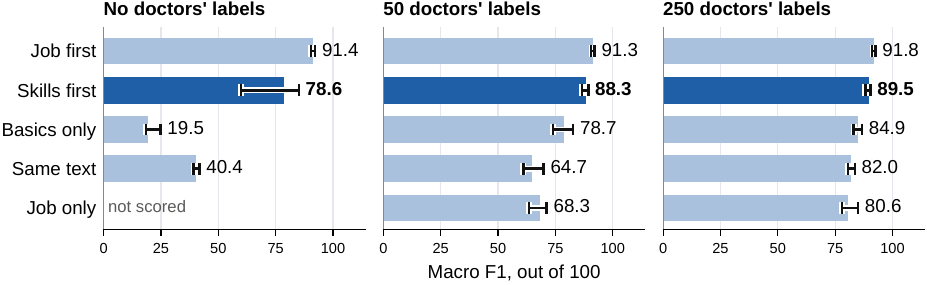}
\caption{Main score on the 2,088 locked questions. Bars are means of 10 repeats, and the thin lines run from the lowest repeat to the highest. Skills first, the version this paper is about, is in dark blue. The model that labelled the lessons, \luna, scores 92.1.}
\label{fig:scores}
\end{figure*}

\subsection{Main result}

\begin{figure*}[t]
\centering
\includegraphics[width=\textwidth]{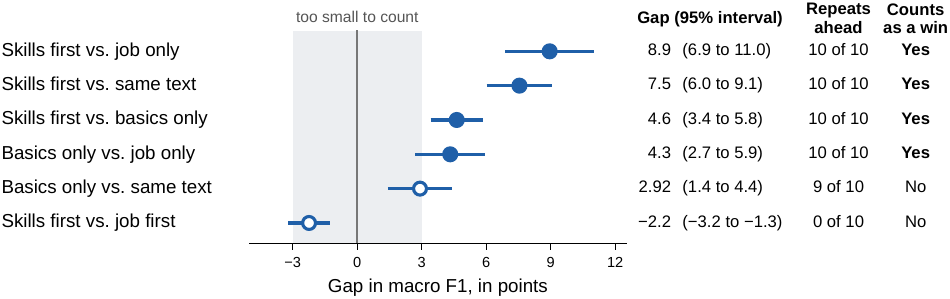}
\caption{The six main comparisons: macro F1 with 250 doctors' labels. Dots are the average gap, and lines the 95\% interval. Filled dots are wins, which need a gap of at least 3 points and a corrected p-value below 0.05. All six corrected p-values are 0.0003 or lower, so the gap decides in every case.}
\label{fig:gaps}
\end{figure*}

Figure~\ref{fig:scores} and Table~\ref{tab:scores} give every score, and Figure~\ref{fig:gaps} the six main comparisons.

\begin{table*}[t]
\centering
\begin{widetable}{lcccccc}
\toprule
 & \multicolumn{3}{c}{Macro F1} & \multicolumn{3}{c}{Right both ways round} \\
\cmidrule(lr){2-4}\cmidrule(l){5-7}
Doctors' labels & 0 & 50 & 250 & 0 & 50 & 250 \\
\midrule
Job first & \textbf{91.4}{\scriptsize\,$\pm$\,0.5} & \textbf{91.3}{\scriptsize\,$\pm$\,0.4} & \textbf{91.8}{\scriptsize\,$\pm$\,0.4} & \textbf{90.9}{\scriptsize\,$\pm$\,0.6} & \textbf{90.8}{\scriptsize\,$\pm$\,0.6} & \textbf{91.2}{\scriptsize\,$\pm$\,0.5} \\
Skills first & 78.6{\scriptsize\,$\pm$\,7.1} & 88.3{\scriptsize\,$\pm$\,0.8} & 89.5{\scriptsize\,$\pm$\,0.6} & 43.5{\scriptsize\,$\pm$\,3.6} & 77.4{\scriptsize\,$\pm$\,2.4} & 84.1{\scriptsize\,$\pm$\,1.3} \\
Basics only & 19.5{\scriptsize\,$\pm$\,2.0} & 78.7{\scriptsize\,$\pm$\,2.5} & 84.9{\scriptsize\,$\pm$\,1.0} & 39.0{\scriptsize\,$\pm$\,0.1} & 57.7{\scriptsize\,$\pm$\,6.7} & 77.8{\scriptsize\,$\pm$\,1.9} \\
Same text & 40.4{\scriptsize\,$\pm$\,0.7} & 64.7{\scriptsize\,$\pm$\,2.9} & 82.0{\scriptsize\,$\pm$\,1.0} & 13.9{\scriptsize\,$\pm$\,0.6} & 37.2{\scriptsize\,$\pm$\,5.9} & 73.4{\scriptsize\,$\pm$\,1.2} \\
Job only & -- & 68.3{\scriptsize\,$\pm$\,2.5} & 80.6{\scriptsize\,$\pm$\,2.1} & -- & 56.3{\scriptsize\,$\pm$\,2.1} & 74.7{\scriptsize\,$\pm$\,2.4} \\
 
\bottomrule
\end{widetable}
\caption{Mean and standard deviation over 10 repeats, out of 100. The best mean in each column is in bold. ``Right both ways round'' leaves out 74 questions that compare with a time point. Job only was not scored without doctors' labels. There, basics only answers ``no clear difference'' 99.5\% of the time, which gives its 19.5.}
\label{tab:scores}
\end{table*}

\paragraph{All five skills help.} Skills first beats job only by 8.9 points and same text by 7.5, so the claim fixed in advance holds. The first gap mixes the effect of the extra summaries with that of the lessons. The second compares versions that saw the same summaries.

\paragraph{The two job lessons beat more naming practice.} Skills first also beats basics only, by 4.6 points. ``Difference or not'' and ``direction'' together give the job's answer, so part of what the skills add may be practice at the job in two halves.

\paragraph{We cannot claim that the basics help.} Basics only beats job only by 4.3 points, but it is 2.92 points ahead of same text, just under the 3 we required. This is a near miss. It is not evidence that the basics do nothing.

\paragraph{Skills first did not beat practising the job.} Job first is ahead in all 10 repeats, by 1.5 to 3.9 points and by 2.2 on average. The interval is clear of zero, but the gap is below 3 points, so by our rule neither version beats the other. We do not call this a tie.

\subsection{Secondary results}

Everything in this section was planned and supports no claim. Table~\ref{tab:secondary} in the appendix gives the same six comparisons on the other scores.

\paragraph{Fewer doctors' labels, larger gaps.} With 50 labels, skills first leads job only by 19.9 points, against 8.9 with 250. Job first loses almost nothing: 91.3 against 91.8.

\paragraph{Before any doctors' label.} Job first scores 91.4 and gains 0.4 points from 250 labels. Skills first starts at 78.6, and 50 labels take it to 88.3. The comparison at zero favours job first, which practised the question in the form used by the test.

\paragraph{What is left of each skill.} Table~\ref{tab:skills} tests each skill after every lesson. Every skill was learned in its own lesson. ``Name the parts'' then fell from 91.8 to 58.1 by the end of the first stage, the kind of forgetting \citet{lehman2019} saw when they trained on evidence first. The learning rate also fell across the lessons, to an average of 11\% of its highest value in the last one, so we cannot separate the effect of order from that of training strength.

\begin{table*}[t]
\centering
\begin{widetable}{lccccc}
\toprule
Tested after & Name the parts & Statistics & Difference & Direction & Find the sentence \\
\midrule
No lessons & 35.3 & 49.6 & 59.7 & 56.3 & 18.9 \\
1. Name the parts & \textbf{91.8} & 63.9 & 59.9 & 59.0 & 25.1 \\
2. Read the statistics & 86.3 & \textbf{100.0} & 69.4 & 58.6 & 43.5 \\
3. Difference or not & 86.6 & 97.6 & \textbf{94.4} & 58.7 & 50.6 \\
4. Direction & 68.5 & 93.9 & 79.1 & \textbf{94.5} & 35.6 \\
5. Find the sentence & 58.1 & 87.4 & 86.9 & 93.7 & \textbf{97.9} \\
250 doctors' labels & 68.8 & 93.3 & 94.6 & 94.6 & 96.8 \\
\midrule
Job first, after its lessons & 43.2 & 88.7 & 93.1 & 85.7 & 50.0 \\
 
\bottomrule
\end{widetable}
\caption{Skill scores for skills first, on skill questions made from the validation questions, averaged over 10 repeats. Scores are the share right. In the first three skills each kind of right answer counts equally. Bold marks a skill straight after its own lesson. The last row shows job first at the end of its first stage. It had no lessons in these skills.}
\label{tab:skills}
\end{table*}

\paragraph{Learned, but not fully used.} We also built an answer from the model's own replies to ``difference or not'' and ``direction''. For skills first this built answer is slightly ahead of the direct one: 80.2 against 78.6 with no doctors' labels, 89.7 against 88.3 with 50 and 90.5 against 89.5 with 250. It was ahead in 7, 10 and 9 of the 10 repeats. These gaps are small. In intervals worked out after the results, the first could be chance (95\% interval $-$3.2 to 6.5) and the last is barely clear of zero (0.03 to 1.9). For every other version the built answer is worse on average. So skills first may know a little more than its direct answers show, as in the gap \citet{press2023} describe, but the built answer does not reach job first.

\subsection{Extra check: the number of passes}
\label{sec:extra}

This check was planned after we saw the results and was not part of the locked plan. Job only read the doctors' labels 40 times, and every other version read them 10 times. More passes can help when examples are few \citep{zhang2021}, so same text might have scored low for that reason alone. We wrote down one rule before any of the 60 extra runs began. The claim that skills beat same text stands only if skills first is at least 3 points ahead of same text \emph{with 40 passes}, in macro F1 with 250 labels, with a corrected p-value below 0.05.

\paragraph{The claim stands.} Skills first leads by 7.4 points (95\% interval 5.5 to 9.3, corrected p below 0.0001), and in all 10 repeats. The original gap was 7.5. With 250 labels, 40 passes instead of 10 changed the macro F1 of same text by $-0.2$ points and that of job only by 0.0.

\paragraph{With 50 labels, passes matter.} They add 4.9 points to same text and 5.7 to job only. The lead of skills first over same text shrinks from 23.5 points to 17.4, so the original gap was too large (Appendix~\ref{app:extra}). Basics only is 2.8 points ahead of same text with 250 labels, still under the 3 we required.

\paragraph{How far to trust it.} The first stage of same text was trained again, because its weights had not been kept. With 10 passes the new runs average 82.3 against 82.0 before, within the 1 point we had allowed. The locked questions had already been used once, and 40 passes was the best of three settings for job only but was never tuned for same text. This makes the check weaker evidence than the main result.

\subsection{Unplanned: kinds of mistakes}

We looked at the patterns in this section after seeing the scores. They only describe these runs.

\begin{table}[t]
\centering\small
\setlength{\tabcolsep}{2pt}
\begin{tabular*}{\columnwidth}{@{\extracolsep{\fill}}lccccc@{}}
\toprule
 & All & Oppo- & False & Missed & Fails \\
 & & site & diff. & diff. & swap \\
\midrule
Job only & 400 & 168 & 149 & 82 & 128 \\
Same text & 372 & 139 & 138 & 95 & 182 \\
Basics only & 310 & 133 & 113 & 64 & 153 \\
Skills first & 214 & 90 & 71 & 54 & 122 \\
Job first & 169 & 61 & 58 & 50 & 28 \\
 
\bottomrule
\end{tabular*}
\caption{Unplanned. Average mistakes per run with 250 doctors' labels, out of 2,088. ``Opposite'' is up for down or the reverse. ``Fails swap'' counts questions right as written and wrong when the treatments swap, out of 2,014.}
\label{tab:errors}
\end{table}

Skills first makes about 45 more mistakes per run than job first, and about 29 of those are answers in the opposite direction (Table~\ref{tab:errors}). The largest difference is after a swap. Skills first gets about 122 questions right as written and then fails when the treatments trade places, against about 28 for job first. Only job first practised, in its first stage, questions whose answer changes with a swap. That may explain much of this gap. We did not test it.

Job first also reached 93.1 on ``difference or not'' and 85.7 on ``direction'' without a lesson in either. It scored only 43.2 on ``name the parts'' and 50.0 on ``find the sentence'', yet it does the job best. It never saw questions in those forms, so the low scores may partly reflect an unfamiliar question.

\section{Limits}

\begin{itemize}
\item \textbf{One model, one job}, and one source of doctors' questions.
\item \textbf{Unequal second stages.} Job only made 40 passes over the doctors' labels, and the others 10. This does not explain the main gap to same text (Section~\ref{sec:extra}), but skills first, basics only and job first were not run with 40.
\item \textbf{Uneven tuning.} Three settings lie at the edge of the range we tried, and basics only had no tuning of its own.
\item \textbf{Lesson labels come from one model} and were checked by another model from the same company, not by a person working blind.
\item \textbf{Hints about evidence.} Skills first and basics only are shown where the evidence is. Job first is not.
\item \textbf{Shared trials.} Two papers can report one trial. We removed lesson summaries that share a registration number with a doctors' article, but only 356 of the 842 locked articles give one. Any that remain would favour every version except job only.
\item \textbf{Known mistakes in the dataset.} Its authors list 82 questions as wrong. After the results we found that 29 of them are among ours, 9 of them locked. Without those 9, each main gap moves by less than 0.1 points and no claim changes.
\item \textbf{Earlier exposure.} The starting model and \luna{} may both have seen these published trials.
\item \textbf{Order.} Nothing here tests the order of the lessons.
\item \textbf{One stage after another.} We did not try training on the lessons and the doctors' labels together, which \citet{weller2022} found better than one after the other when the target task has less data, as ours does.
\end{itemize}

\section{What Changed Along the Way}

The pilot also had a version with five useless lessons of the same shape. It scored far below job only (48.5 against 85.4 with 250 labels, three repeats). We do not know why and have not ruled out a fault, so we conclude nothing from it. Another version of skills first replaced ``find the sentence'' with more naming practice. It scored about the same (90.4 against 91.5 with 250 labels, 90.2 against 90.0 with 50, three repeats) and was dropped. After the pilot and before the locked questions were opened, basics only replaced the useless lessons. In the same period, same text moved into the final runs, two main scores became one, the smallest gap that counts was added, and ``practising the job beats the skills'' was added as a possible claim because the pilot pointed that way. We also chose 10 repeats over 20, because of cost and because the pilot's gaps were larger than we had assumed, and removed the 87 linked summaries, which the pilot had used. After the results we added the check in Section~\ref{sec:extra} and left the original results as they were.

\section{Reproducibility}

The code, tests, prompts, settings, the plan with its hashes, article numbers and splits, and every answer and score of the models we trained are at \url{\repourl}. The code has an MIT licence. So does the Evidence Inference 2.0 repository, the source of the questions. The plan was locked in commit \texttt{583d3fe}, and the rule for the extra check was fixed in commit \texttt{abdd410}. The summaries are not released, because each article keeps its own licence. The labels from \luna{} are not released, because the provider's terms do not clearly allow it. For its answers and for the label checks we release only totals. One of the six locked hashes covers the code together with the private summaries and lesson labels, so readers cannot check that one. The trained weights are not released either, and those of the main runs were not kept. Two separate sessions of GPT 6.3 Astra were given the raw answers and the written definitions, without our code or scores. They wrote their own scoring code and reached the same averages, gaps and claims. The extra check was scored by two scripts, which gave the same averages and gaps.

\section{Use of AI Tools}

\luna{} labelled the lesson findings and was scored on the doctors' questions. GPT 6.3 Astra checked a sample of the labels and separately rechecked the scoring. Most of the code and project documents were written with Claude, an AI assistant, under the first author's direction, and this manuscript was drafted with Claude, which also helped find and check the earlier papers cited here. A separate Claude session checked the paper against the repository. Both authors approved this use of AI tools and take responsibility for all of the content.

\bibliography{refs}

\begin{thebibliography}{55}
\providecommand{\natexlab}[1]{#1}

\bibitem[{Asai and Hajishirzi(2020)}]{asai2020}
Akari Asai and Hannaneh Hajishirzi. 2020.
\newblock \href {https://doi.org/10.18653/v1/2020.acl-main.499} {Logic-guided
  data augmentation and regularization for consistent question answering}.
\newblock In \emph{Proceedings of the 58th Annual Meeting of the Association
  for Computational Linguistics}.

\bibitem[{Ashok and May(2025)}]{ashok2025}
Dhananjay Ashok and Jonathan May. 2025.
\newblock \href {https://doi.org/10.18653/v1/2025.acl-short.30} {A little human
  data goes a long way}.
\newblock In \emph{Proceedings of the 63rd Annual Meeting of the Association
  for Computational Linguistics (Volume 2: Short Papers)}.

\bibitem[{Bengio et~al.(2009)Bengio, Louradour, Collobert, and
  Weston}]{bengio2009}
Yoshua Bengio, J{\'e}r{\^o}me Louradour, Ronan Collobert, and Jason Weston.
  2009.
\newblock \href {https://doi.org/10.1145/1553374.1553380} {Curriculum
  learning}.
\newblock In \emph{Proceedings of the 26th Annual International Conference on
  Machine Learning}, pages 41--48.

\bibitem[{Borah et~al.(2017)Borah, Brown, Capers, and Kaiser}]{borah2017}
Rohit Borah, Andrew~W. Brown, Patrice~L. Capers, and Kathryn~A. Kaiser. 2017.
\newblock \href {https://doi.org/10.1136/bmjopen-2016-012545} {Analysis of the
  time and workers needed to conduct systematic reviews of medical
  interventions using data from the {PROSPERO} registry}.
\newblock \emph{BMJ Open}, 7(2):e012545.

\bibitem[{Card et~al.(2020)Card, Henderson, Khandelwal, Jia, Mahowald, and
  Jurafsky}]{card2020}
Dallas Card, Peter Henderson, Urvashi Khandelwal, Robin Jia, Kyle Mahowald, and
  Dan Jurafsky. 2020.
\newblock \href {https://doi.org/10.18653/v1/2020.emnlp-main.745} {With little
  power comes great responsibility}.
\newblock In \emph{Proceedings of the 2020 Conference on Empirical Methods in
  Natural Language Processing (EMNLP)}.

\bibitem[{Chang and Lu(2021)}]{chang2021}
Ting-Yun Chang and Chi-Jen Lu. 2021.
\newblock \href {https://doi.org/10.18653/v1/2021.findings-emnlp.61}
  {Rethinking why intermediate-task fine-tuning works}.
\newblock In \emph{Findings of the Association for Computational Linguistics:
  EMNLP 2021}.

\bibitem[{Cheng et~al.(2025)Cheng, Yin, Zhou, Li, Wang, Pan, Wang, and
  Zhong}]{cheng2025}
Sitao Cheng, Xunjian Yin, Ruiwen Zhou, Yuxuan Li, Xinyi Wang, Liangming Pan,
  William~Yang Wang, and Victor Zhong. 2025.
\newblock \href {https://arxiv.org/abs/2512.01970} {Atomic skills are the
  prerequisite: When reinforcement learning synthesizes compositional
  reasoning, and when it only amplifies}.
\newblock \emph{Preprint}, arXiv:2512.01970.

\bibitem[{Devlin et~al.(2019)Devlin, Chang, Lee, and Toutanova}]{devlin2019}
Jacob Devlin, Ming-Wei Chang, Kenton Lee, and Kristina Toutanova. 2019.
\newblock \href {https://doi.org/10.18653/v1/N19-1423} {{BERT}: Pre-training of
  deep bidirectional transformers for language understanding}.
\newblock In \emph{Proceedings of the 2019 Conference of the North American
  Chapter of the Association for Computational Linguistics: Human Language
  Technologies, Volume 1 (Long and Short Papers)}.

\bibitem[{DeYoung et~al.(2020)DeYoung, Lehman, Nye, Marshall, and
  Wallace}]{deyoung2020}
Jay DeYoung, Eric Lehman, Benjamin Nye, Iain Marshall, and Byron~C. Wallace.
  2020.
\newblock \href {https://doi.org/10.18653/v1/2020.bionlp-1.13} {Evidence
  inference 2.0: More data, better models}.
\newblock In \emph{Proceedings of the 19th SIGBioMed Workshop on Biomedical
  Language Processing}.

\bibitem[{Dodge et~al.(2020)Dodge, Ilharco, Schwartz, Farhadi, Hajishirzi, and
  Smith}]{dodge2020}
Jesse Dodge, Gabriel Ilharco, Roy Schwartz, Ali Farhadi, Hannaneh Hajishirzi,
  and Noah Smith. 2020.
\newblock \href {https://arxiv.org/abs/2002.06305} {Fine-tuning pretrained
  language models: Weight initializations, data orders, and early stopping}.
\newblock \emph{Preprint}, arXiv:2002.06305.

\bibitem[{G{\"u}l{\c c}ehre and Bengio(2016)}]{gulcehre2016}
{\c C}a{\u g}lar G{\"u}l{\c c}ehre and Yoshua Bengio. 2016.
\newblock Knowledge matters: Importance of prior information for optimization.
\newblock \emph{Journal of Machine Learning Research}, 17(8):1--32.

\bibitem[{Gururangan et~al.(2020)Gururangan, Marasovi{\'c}, Swayamdipta, Lo,
  Beltagy, Downey, and Smith}]{gururangan2020}
Suchin Gururangan, Ana Marasovi{\'c}, Swabha Swayamdipta, Kyle Lo, Iz~Beltagy,
  Doug Downey, and Noah~A. Smith. 2020.
\newblock \href {https://doi.org/10.18653/v1/2020.acl-main.740} {Don't stop
  pretraining: Adapt language models to domains and tasks}.
\newblock In \emph{Proceedings of the 58th Annual Meeting of the Association
  for Computational Linguistics}.

\bibitem[{He et~al.(2026)He, Li, Wang, and Vitercik}]{he2026}
Yu~He, Yingxi Li, Yifei Wang, and Ellen Vitercik. 2026.
\newblock \href {https://arxiv.org/abs/2609.19465} {Compositional reasoning in
  language models under reinforcement learning post-training}.
\newblock \emph{Preprint}, arXiv:2609.19465.

\bibitem[{Hinton et~al.(2015)Hinton, Vinyals, and Dean}]{hinton2015}
Geoffrey Hinton, Oriol Vinyals, and Jeff Dean. 2015.
\newblock \href {https://arxiv.org/abs/1503.02531} {Distilling the knowledge in
  a neural network}.
\newblock \emph{Preprint}, arXiv:1503.02531.

\bibitem[{Holm(1979)}]{holm1979}
Sture Holm. 1979.
\newblock A simple sequentially rejective multiple test procedure.
\newblock \emph{Scandinavian Journal of Statistics}, 6(2):65--70.

\bibitem[{Hsieh et~al.(2023)Hsieh, Li, Yeh, Nakhost, Fujii, Ratner, Krishna,
  Lee, and Pfister}]{hsieh2023}
Cheng-Yu Hsieh, Chun-Liang Li, Chih-Kuan Yeh, Hootan Nakhost, Yasuhisa Fujii,
  Alexander Ratner, Ranjay Krishna, Chen-Yu Lee, and Tomas Pfister. 2023.
\newblock \href {https://doi.org/10.18653/v1/2023.findings-acl.507} {Distilling
  step-by-step! {O}utperforming larger language models with less training data
  and smaller model sizes}.
\newblock In \emph{Findings of the Association for Computational Linguistics:
  ACL 2023}.

\bibitem[{Huang et~al.(2020)Huang, Liu, and Bowman}]{huang2020}
William Huang, Haokun Liu, and Samuel~R. Bowman. 2020.
\newblock \href {https://doi.org/10.18653/v1/2020.insights-1.13}
  {Counterfactually-augmented {SNLI} training data does not yield better
  generalization than unaugmented data}.
\newblock In \emph{Proceedings of the First Workshop on Insights from Negative
  Results in NLP}.

\bibitem[{Jin et~al.(2020)Jin, Tan, Chen, Liu, and Huang}]{jin2020}
Qiao Jin, Chuanqi Tan, Mosha Chen, Xiaozhong Liu, and Songfang Huang. 2020.
\newblock \href {https://doi.org/10.18653/v1/2020.emnlp-main.114} {Predicting
  clinical trial results by implicit evidence integration}.
\newblock In \emph{Proceedings of the 2020 Conference on Empirical Methods in
  Natural Language Processing (EMNLP)}.

\bibitem[{Joshi and He(2022)}]{joshi2022}
Nitish Joshi and He~He. 2022.
\newblock \href {https://doi.org/10.18653/v1/2022.acl-long.256} {An
  investigation of the (in)effectiveness of counterfactually augmented data}.
\newblock In \emph{Proceedings of the 60th Annual Meeting of the Association
  for Computational Linguistics (Volume 1: Long Papers)}.

\bibitem[{Kang et~al.(2023)Kang, Xu, and Ritter}]{kang2023}
Junmo Kang, Wei Xu, and Alan Ritter. 2023.
\newblock \href {https://doi.org/10.18653/v1/2023.acl-long.622} {Distill or
  annotate? {C}ost-efficient fine-tuning of compact models}.
\newblock In \emph{Proceedings of the 61st Annual Meeting of the Association
  for Computational Linguistics (Volume 1: Long Papers)}.

\bibitem[{Kaushik et~al.(2020)Kaushik, Hovy, and Lipton}]{kaushik2020}
Divyansh Kaushik, Eduard Hovy, and Zachary~C. Lipton. 2020.
\newblock \href {https://arxiv.org/abs/1909.12434} {Learning the difference
  that makes a difference with counterfactually-augmented data}.
\newblock In \emph{International Conference on Learning Representations}.

\bibitem[{Khan and Misri(2026)}]{khan2026}
Mohammed~Nayeem Khan and Aliyas~Ahmad Misri. 2026.
\newblock \href {https://arxiv.org/abs/2611.16498} {How many {LLM}-labelled
  rows does a decision encoder need, and how wrong can the labels be?}
\newblock \emph{Preprint}, arXiv:2611.16498.

\bibitem[{Kirkpatrick et~al.(2017)Kirkpatrick, Pascanu, Rabinowitz, Veness,
  Desjardins, Rusu, Milan, Quan, Ramalho, Grabska-Barwinska, Hassabis, Clopath,
  Kumaran, and Hadsell}]{kirkpatrick2017}
James Kirkpatrick, Razvan Pascanu, Neil Rabinowitz, Joel Veness, Guillaume
  Desjardins, Andrei~A. Rusu, Kieran Milan, John Quan, Tiago Ramalho, Agnieszka
  Grabska-Barwinska, Demis Hassabis, Claudia Clopath, Dharshan Kumaran, and
  Raia Hadsell. 2017.
\newblock \href {https://doi.org/10.1073/pnas.1611835114} {Overcoming
  catastrophic forgetting in neural networks}.
\newblock \emph{Proceedings of the National Academy of Sciences},
  114(13):3521--3526.

\bibitem[{Koh et~al.(2020)Koh, Nguyen, Tang, Mussmann, Pierson, Kim, and
  Liang}]{koh2020}
Pang~Wei Koh, Thao Nguyen, Yew~Siang Tang, Stephen Mussmann, Emma Pierson, Been
  Kim, and Percy Liang. 2020.
\newblock \href {https://proceedings.mlr.press/v119/koh20a.html} {Concept
  bottleneck models}.
\newblock In \emph{Proceedings of the 37th International Conference on Machine
  Learning}.

\bibitem[{Kotha and Liang(2026)}]{kotha2026}
Suhas Kotha and Percy Liang. 2026.
\newblock \href {https://arxiv.org/abs/2603.04964} {Replaying pre-training data
  improves fine-tuning}.
\newblock \emph{Preprint}, arXiv:2603.04964.

\bibitem[{Lehman et~al.(2019)Lehman, DeYoung, Barzilay, and
  Wallace}]{lehman2019}
Eric Lehman, Jay DeYoung, Regina Barzilay, and Byron~C. Wallace. 2019.
\newblock \href {https://doi.org/10.18653/v1/N19-1371} {Inferring which medical
  treatments work from reports of clinical trials}.
\newblock In \emph{Proceedings of the 2019 Conference of the North American
  Chapter of the Association for Computational Linguistics: Human Language
  Technologies, Volume 1 (Long and Short Papers)}, pages 3705--3717.

\bibitem[{Li(2026)}]{li2026}
Johann~Emmanuel Li. 2026.
\newblock \href {https://arxiv.org/abs/2610.07019} {Calibrated evidence
  inference with a small, permissively licensed open model}.
\newblock \emph{Preprint}, arXiv:2610.07019.

\bibitem[{Lin et~al.(2026)Lin, Guo, Sun, Zhao, Zeng, Chen, Yao, Wen, Peng, and
  Wang}]{lin2026}
Yan Lin, Zhongliang Guo, Jingyu Sun, Qiyan Zhao, Ruihong Zeng, Ying Chen,
  Zhengtao Yao, Yan Wen, Kunyu Peng, and Yuxia Wang. 2026.
\newblock \href {https://arxiv.org/abs/2611.34398} {When skills fail to
  compose: Compatibility and retention in language models}.
\newblock \emph{Preprint}, arXiv:2611.34398.

\bibitem[{Loshchilov and Hutter(2019)}]{loshchilov2019}
Ilya Loshchilov and Frank Hutter. 2019.
\newblock \href {https://arxiv.org/abs/1711.05101} {Decoupled weight decay
  regularization}.
\newblock In \emph{International Conference on Learning Representations}.

\bibitem[{Lu and Smith(2025)}]{lu2025}
Yucheng Lu and Kazimier Smith. 2025.
\newblock \href {https://arxiv.org/abs/2504.15432} {Feeding {LLM} annotations
  to {BERT} classifiers at your own risk}.
\newblock \emph{Preprint}, arXiv:2504.15432.

\bibitem[{Ma and Anand(2026)}]{ma2026}
Ellen Ma and Nikhil Anand. 2026.
\newblock \href {https://arxiv.org/abs/2611.38365} {Irreducible supervision
  enables compositional generalization in post-training}.
\newblock \emph{Preprint}, arXiv:2611.38365.

\bibitem[{Mordig et~al.(2026)Mordig, Opedal, Liu, and
  Sch{\"o}lkopf}]{mordig2026}
Maximilian Mordig, Andreas Opedal, Weiyang Liu, and Bernhard Sch{\"o}lkopf.
  2026.
\newblock \href {https://arxiv.org/abs/2603.27226} {Rethinking easy-to-hard:
  Limits of curriculum learning in post-training for deductive reasoning}.
\newblock \emph{Preprint}, arXiv:2603.27226.

\bibitem[{Mosbach et~al.(2021)Mosbach, Andriushchenko, and
  Klakow}]{mosbach2021}
Marius Mosbach, Maksym Andriushchenko, and Dietrich Klakow. 2021.
\newblock \href {https://arxiv.org/abs/2006.04884} {On the stability of
  fine-tuning {BERT}: Misconceptions, explanations, and strong baselines}.
\newblock In \emph{International Conference on Learning Representations}.

\bibitem[{Ni et~al.(2023)Ni, Jin, Wang, Sachan, and Leippold}]{ni2023}
Jingwei Ni, Zhijing Jin, Qian Wang, Mrinmaya Sachan, and Markus Leippold. 2023.
\newblock \href {https://doi.org/10.18653/v1/2023.acl-long.412} {When does
  aggregating multiple skills with multi-task learning work? {A} case study in
  financial {NLP}}.
\newblock In \emph{Proceedings of the 61st Annual Meeting of the Association
  for Computational Linguistics (Volume 1: Long Papers)}.

\bibitem[{Nye et~al.(2020)Nye, DeYoung, Lehman, Nenkova, Marshall, and
  Wallace}]{nye2020}
Benjamin~E. Nye, Jay DeYoung, Eric Lehman, Ani Nenkova, Iain~J. Marshall, and
  Byron~C. Wallace. 2020.
\newblock \href {https://arxiv.org/abs/2010.03550} {Understanding clinical
  trial reports: Extracting medical entities and their relations}.
\newblock In \emph{AMIA Annual Symposium Proceedings}.

\bibitem[{Pangakis and Wolken(2024)}]{pangakis2024}
Nicholas Pangakis and Samuel Wolken. 2024.
\newblock \href {https://doi.org/10.18653/v1/2024.nlpcss-1.9} {Knowledge
  distillation in automated annotation: Supervised text classification with
  {LLM}-generated training labels}.
\newblock In \emph{Proceedings of the Sixth Workshop on Natural Language
  Processing and Computational Social Science (NLP+CSS 2024)}.

\bibitem[{Phang et~al.(2018)Phang, F{\'e}vry, and Bowman}]{phang2018}
Jason Phang, Thibault F{\'e}vry, and Samuel~R. Bowman. 2018.
\newblock \href {https://arxiv.org/abs/1811.01088} {Sentence encoders on
  {STILTs}: Supplementary training on intermediate labeled-data tasks}.
\newblock \emph{Preprint}, arXiv:1811.01088.

\bibitem[{Poth et~al.(2021)Poth, Pfeiffer, R{\"u}ckl{\'e}, and
  Gurevych}]{poth2021}
Clifton Poth, Jonas Pfeiffer, Andreas R{\"u}ckl{\'e}, and Iryna Gurevych. 2021.
\newblock \href {https://doi.org/10.18653/v1/2021.emnlp-main.827} {What to
  pre-train on? {E}fficient intermediate task selection}.
\newblock In \emph{Proceedings of the 2021 Conference on Empirical Methods in
  Natural Language Processing}.

\bibitem[{Press et~al.(2023)Press, Zhang, Min, Schmidt, Smith, and
  Lewis}]{press2023}
Ofir Press, Muru Zhang, Sewon Min, Ludwig Schmidt, Noah~A. Smith, and Mike
  Lewis. 2023.
\newblock \href {https://doi.org/10.18653/v1/2023.findings-emnlp.378}
  {Measuring and narrowing the compositionality gap in language models}.
\newblock In \emph{Findings of the Association for Computational Linguistics:
  EMNLP 2023}.

\bibitem[{Pruksachatkun et~al.(2020)Pruksachatkun, Phang, Liu, Htut, Zhang,
  Pang, Vania, Kann, and Bowman}]{pruksachatkun2020}
Yada Pruksachatkun, Jason Phang, Haokun Liu, Phu~Mon Htut, Xiaoyi Zhang,
  Richard~Yuanzhe Pang, Clara Vania, Katharina Kann, and Samuel~R. Bowman.
  2020.
\newblock \href {https://doi.org/10.18653/v1/2020.acl-main.467}
  {Intermediate-task transfer learning with pretrained language models: When
  and why does it work?}
\newblock In \emph{Proceedings of the 58th Annual Meeting of the Association
  for Computational Linguistics}.

\bibitem[{Ravichander et~al.(2021)Ravichander, Belinkov, and
  Hovy}]{ravichander2021}
Abhilasha Ravichander, Yonatan Belinkov, and Eduard Hovy. 2021.
\newblock \href {https://doi.org/10.18653/v1/2021.eacl-main.295} {Probing the
  probing paradigm: Does probing accuracy entail task relevance?}
\newblock In \emph{Proceedings of the 16th Conference of the European Chapter
  of the Association for Computational Linguistics: Main Volume}.

\bibitem[{Satterthwaite(1946)}]{satterthwaite1946}
Franklin~E. Satterthwaite. 1946.
\newblock \href {https://doi.org/10.2307/3002019} {An approximate distribution
  of estimates of variance components}.
\newblock \emph{Biometrics Bulletin}, 2(6):110--114.

\bibitem[{Schick and Sch{\"u}tze(2021)}]{schick2021}
Timo Schick and Hinrich Sch{\"u}tze. 2021.
\newblock \href {https://doi.org/10.18653/v1/2021.eacl-main.20} {Exploiting
  cloze-questions for few-shot text classification and natural language
  inference}.
\newblock In \emph{Proceedings of the 16th Conference of the European Chapter
  of the Association for Computational Linguistics: Main Volume}.

\bibitem[{Shalev-Shwartz and Shashua(2016)}]{shalevshwartz2016}
Shai Shalev-Shwartz and Amnon Shashua. 2016.
\newblock \href {https://arxiv.org/abs/1604.06915} {On the sample complexity of
  end-to-end training vs. semantic abstraction training}.
\newblock \emph{Preprint}, arXiv:1604.06915.

\bibitem[{Sounack et~al.(2025)Sounack, Davis, Durieux, Chaffin, Pollard,
  Lehman, Johnson, McDermott, Naumann, and Lindvall}]{sounack2025}
Thomas Sounack, Joshua Davis, Brigitte Durieux, Antoine Chaffin, Tom~J.
  Pollard, Eric Lehman, Alistair E.~W. Johnson, Matthew McDermott, Tristan
  Naumann, and Charlotta Lindvall. 2025.
\newblock \href {https://arxiv.org/abs/2506.10896} {{BioClinical ModernBERT}: A
  state-of-the-art long-context encoder for biomedical and clinical {NLP}}.
\newblock \emph{Preprint}, arXiv:2506.10896.

\bibitem[{Surkov et~al.(2022)Surkov, Mosin, and Yamshchikov}]{surkov2022}
Maxim Surkov, Vladislav Mosin, and Ivan~P. Yamshchikov. 2022.
\newblock \href {https://doi.org/10.18653/v1/2022.insights-1.16} {Do data-based
  curricula work?}
\newblock In \emph{Proceedings of the Third Workshop on Insights from Negative
  Results in NLP}.

\bibitem[{Uesato et~al.(2022)Uesato, Kushman, Kumar, Song, Siegel, Wang,
  Creswell, Irving, and Higgins}]{uesato2022}
Jonathan Uesato, Nate Kushman, Ramana Kumar, Francis Song, Noah Siegel, Lisa
  Wang, Antonia Creswell, Geoffrey Irving, and Irina Higgins. 2022.
\newblock \href {https://arxiv.org/abs/2211.14275} {Solving math word problems
  with process- and outcome-based feedback}.
\newblock \emph{Preprint}, arXiv:2211.14275.

\bibitem[{Vu et~al.(2020)Vu, Wang, Munkhdalai, Sordoni, Trischler,
  Mattarella-Micke, Maji, and Iyyer}]{vu2020}
Tu~Vu, Tong Wang, Tsendsuren Munkhdalai, Alessandro Sordoni, Adam Trischler,
  Andrew Mattarella-Micke, Subhransu Maji, and Mohit Iyyer. 2020.
\newblock \href {https://doi.org/10.18653/v1/2020.emnlp-main.635} {Exploring
  and predicting transferability across {NLP} tasks}.
\newblock In \emph{Proceedings of the 2020 Conference on Empirical Methods in
  Natural Language Processing (EMNLP)}.

\bibitem[{Wadhwa et~al.(2023)Wadhwa, DeYoung, Nye, Amir, and
  Wallace}]{wadhwa2023}
Somin Wadhwa, Jay DeYoung, Benjamin Nye, Silvio Amir, and Byron~C. Wallace.
  2023.
\newblock \href {https://proceedings.mlr.press/v219/wadhwa23a.html} {Jointly
  extracting interventions, outcomes, and findings from {RCT} reports with
  {LLMs}}.
\newblock In \emph{Proceedings of the 8th Machine Learning for Healthcare
  Conference}, pages 754--771.

\bibitem[{Warner et~al.(2025)Warner, Chaffin, Clavi{\'e}, Weller,
  Hallstr{\"o}m, Taghadouini, Gallagher, Biswas, Ladhak, Aarsen, Adams, Howard,
  and Poli}]{warner2025}
Benjamin Warner, Antoine Chaffin, Benjamin Clavi{\'e}, Orion Weller, Oskar
  Hallstr{\"o}m, Said Taghadouini, Alexis Gallagher, Raja Biswas, Faisal
  Ladhak, Tom Aarsen, Griffin~Thomas Adams, Jeremy Howard, and Iacopo Poli.
  2025.
\newblock \href {https://doi.org/10.18653/v1/2025.acl-long.127} {Smarter,
  better, faster, longer: A modern bidirectional encoder for fast, memory
  efficient, and long context finetuning and inference}.
\newblock In \emph{Proceedings of the 63rd Annual Meeting of the Association
  for Computational Linguistics (Volume 1: Long Papers)}.

\bibitem[{Weller et~al.(2022)Weller, Seppi, and Gardner}]{weller2022}
Orion Weller, Kevin Seppi, and Matt Gardner. 2022.
\newblock \href {https://doi.org/10.18653/v1/2022.acl-short.30} {When to use
  multi-task learning vs intermediate fine-tuning for pre-trained encoder
  transfer learning}.
\newblock In \emph{Proceedings of the 60th Annual Meeting of the Association
  for Computational Linguistics (Volume 2: Short Papers)}.

\bibitem[{Wickens et~al.(2013)Wickens, Hutchins, Carolan, and
  Cumming}]{wickens2013}
Christopher~D. Wickens, Shaun Hutchins, Thomas Carolan, and John Cumming. 2013.
\newblock \href {https://doi.org/10.1177/0018720812451994} {Effectiveness of
  part-task training and increasing-difficulty training strategies: A
  meta-analysis approach}.
\newblock \emph{Human Factors}, 55(2):461--470.

\bibitem[{Wu et~al.(2021)Wu, Dyer, and Neyshabur}]{wu2021}
Xiaoxia Wu, Ethan Dyer, and Behnam Neyshabur. 2021.
\newblock \href {https://arxiv.org/abs/2012.03107} {When do curricula work?}
\newblock In \emph{International Conference on Learning Representations}.

\bibitem[{Yin et~al.(2026)Yin, Liu, Leqi, Ye, and Durrett}]{yin2026}
Fangcong Yin, Zeyu~Leo Liu, Liu Leqi, Xi~Ye, and Greg Durrett. 2026.
\newblock \href {https://doi.org/10.18653/2026.findings-emnlp.1408} {Learning
  composable chains-of-thought}.
\newblock In \emph{Findings of the Association for Computational Linguistics:
  EMNLP 2026}.

\bibitem[{Zhang et~al.(2021)Zhang, Wu, Katiyar, Weinberger, and
  Artzi}]{zhang2021}
Tianyi Zhang, Felix Wu, Arzoo Katiyar, Kilian~Q. Weinberger, and Yoav Artzi.
  2021.
\newblock \href {https://arxiv.org/abs/2006.05987} {Revisiting few-sample
  {BERT} fine-tuning}.
\newblock In \emph{International Conference on Learning Representations}.

\end{thebibliography}

\clearpage
\onecolumn
\appendix
\renewcommand{\arraystretch}{1.0}\setlength{\intextsep}{7pt plus 1pt minus 2pt}\captionsetup{skip=4pt}
\section{Tuning Scores}
\label{app:tuning}

\begin{table}[h!]
\centering
\begin{widetable}{llccc}
\toprule
Version & Setting & 50 doctors' labels & 250 doctors' labels & Mean of the two scores, 250 \\
\midrule
Job only & 10 passes & 66.9 / 39.7 & 86.9 / 78.5 & 82.7 \\
 & 20 passes & 46.4 / 49.5 & 86.0 / 80.1 & 83.1 \\
 & \textbf{40 passes} & 72.3 / 60.9 & 86.1 / 81.1 & \textbf{83.6} \\
\midrule
Same text & $\mathbf{10^{-5}}$ & 69.5 / 48.9 & 85.6 / 77.3 & \textbf{81.5} \\
 & $3\times10^{-5}$ & 71.6 / 48.8 & 85.1 / 76.2 & 80.7 \\
 & $10^{-4}$ & 63.2 / 46.4 & 84.6 / 76.2 & 80.4 \\
\midrule
Skills first & $10^{-5}$ & 83.4 / 68.4 & 86.1 / 81.2 & 83.6 \\
 & $\mathbf{3\times10^{-5}}$ & 82.4 / 69.0 & 88.2 / 82.6 & \textbf{85.4} \\
 & $10^{-4}$ & 84.7 / 70.9 & 87.2 / 82.4 & 84.8 \\
\midrule
Job first & $10^{-5}$ & 85.7 / 81.1 & 88.6 / 84.6 & 86.6 \\
 & $3\times10^{-5}$ & 88.3 / 84.3 & 89.2 / 87.0 & 88.1 \\
 & $\mathbf{10^{-4}}$ & 88.2 / 85.8 & 89.9 / 88.4 & \textbf{89.2} \\
\bottomrule
\end{widetable}
\caption{Pilot tuning on the 600 validation questions with 3,000 findings: macro F1 / right both ways round, averaged over two repeats. The setting with the best mean of the two scores at 250 doctors' labels was kept (bold). One of the two 20-pass runs with 50 labels collapsed to 19.0 macro F1.}
\label{tab:tuning}
\end{table}

\section{Secondary Comparisons}

\begin{table}[h!]
\centering
\begin{widetable}{lccc}
\toprule
Comparison & Both ways round, 250 labels & Macro F1, 50 labels & Both ways round, 50 labels \\
\midrule
Skills first vs.\ job only & 9.4 (7.1 to 11.6) & 19.9 (17.5 to 22.4) & 21.1 (18.3 to 23.8) \\
Skills first vs.\ same text & 10.7 (8.8 to 12.6) & 23.5 (21.1 to 26.0) & 40.2 (34.7 to 45.6) \\
Skills first vs.\ basics only & 6.3 (4.7 to 7.8) & 9.6 (7.5 to 11.6) & 19.7 (15.0 to 24.4) \\
Basics only vs.\ job only & 3.1 (1.2 to 5.0) & 10.4 (7.4 to 13.3) & 1.4 ($-$3.7 to 6.5) \\
Basics only vs.\ same text & 4.4 (2.3 to 6.6) & 14.0 (11.2 to 16.8) & 20.5 (14.2 to 26.8) \\
Skills first vs.\ job first & $-$7.1 ($-$8.5 to $-$5.7) & $-$3.0 ($-$4.2 to $-$1.9) & $-$13.4 ($-$15.6 to $-$11.2) \\
 
\bottomrule
\end{widetable}
\caption{Secondary comparisons: gap in points, with 95\% intervals. They support no claim. Here same text made 10 passes over the doctors' labels. With 40, the gaps to it are smaller, above all with 50 labels (Table~\ref{tab:extragaps}).}
\label{tab:secondary}
\end{table}

\section{Extra Check on the Number of Passes}
\label{app:extra}

\begin{table}[h!]
\centering
\begin{widetable}{lccccc}
\toprule
 & & \multicolumn{2}{c}{250 doctors' labels} & \multicolumn{2}{c}{50 doctors' labels} \\
\cmidrule(lr){3-4}\cmidrule(l){5-6}
Version & Passes & Macro F1 & Both ways round & Macro F1 & Both ways round \\
\midrule
Skills first, original & 10 & 89.5 & 84.1 & 88.3 & 77.4 \\
\midrule
Same text, original & 10 & 82.0 & 73.4 & 64.7 & 37.2 \\
Same text, trained again & 10 & 82.3 & 73.8 & 66.0 & 40.1 \\
Same text, trained again & 40 & 82.1 & 75.5 & 70.9 & 59.1 \\
\midrule
Job only & 10 & 80.6 & 72.6 & 62.6 & 36.1 \\
Job only, original & 40 & 80.6 & 74.7 & 68.3 & 56.3 \\
\bottomrule
\end{widetable}
\caption{Average scores over 10 repeats in the extra check, next to the original runs.}
\label{tab:extra}
\end{table}

\begin{table}[h!]
\centering
\begin{widetable}{lcccc}
\toprule
 & \multicolumn{2}{c}{Skills first over same text} & \multicolumn{2}{c}{Basics only over same text} \\
\cmidrule(lr){2-3}\cmidrule(l){4-5}
Score and labels & 10 passes, original & 40 passes & 10 passes, original & 40 passes \\
\midrule
Macro F1, 250 & 7.5 (6.0 to 9.1) & \textbf{7.4 (5.5 to 9.3)} & 2.9 (1.4 to 4.4) & 2.8 (0.9 to 4.6) \\
Both ways round, 250 & 10.7 (8.8 to 12.6) & 8.5 (6.7 to 10.4) & 4.4 (2.3 to 6.6) & 2.3 (0.5 to 4.1) \\
Macro F1, 50 & 23.5 (21.1 to 26.0) & 17.4 (14.1 to 20.7) & 14.0 (11.2 to 16.8) & 7.8 (4.6 to 11.1) \\
Both ways round, 50 & 40.2 (34.7 to 45.6) & 18.3 (14.6 to 22.0) & 20.5 (14.2 to 26.8) & $-$1.3 ($-$7.0 to 4.3) \\
\bottomrule
\end{widetable}
\caption{Gaps to same text in points, with 95\% intervals, when same text makes 10 or 40 passes. Only the gap in bold decides a claim.}
\label{tab:extragaps}
\end{table}

\end{document}